\documentclass[11pt]{scrartcl}

\usepackage[a4paper,total={16.5cm,24cm}]{geometry}
\usepackage[T1]{fontenc}
\usepackage[tt=false,type1=true]{libertine}
\usepackage[varqu]{zi4}
\usepackage{microtype}

\usepackage{authblk}

\title{Understanding Pareto Compliant Quality Indicators via Axiomatic Analysis}
\author{Maximilian T. Wittmann}
\author{Niclas Boehmer}
\affil{Hasso-Plattner-Institute, University of Potsdam, Germany}
\date{}

\usepackage{mathtools}
\usepackage{amsthm}
\usepackage[libertine]{newtxmath}
\usepackage{dsfont}
\usepackage{thmtools}

\DeclareMathOperator{\Vol}{Vol}
\DeclareMathOperator{\argmin}{arg\,min}
\newcommand*{\R}{\mathbb{R}}

\newcommand*{\veps}{\varepsilon}

\usepackage{tikz}
\usepackage{csquotes}
\usepackage{natbib}
\usepackage[pagebackref]{hyperref}
\hypersetup{
    colorlinks=true,
    citecolor=green!50!black,
    linkcolor=red!60!black,
}

\usepackage[nameinlink]{cleveref}

\declaretheorem[name=Theorem]{theorem}
\declaretheorem[sibling=theorem,name=Lemma]{lemma}
\declaretheorem[sibling=theorem,name=Corollary]{corollary}

\declaretheorem[name=Axiom]{axiom}
\declaretheorem[numbered=no,name={Axiom~\ref{ax:pareto-compliance}}]{repeatedaxiom}
\declaretheorem[name=Definition]{definition}
\declaretheorem[name=Example]{example}

\begin{document}

\maketitle

\begin{abstract}
Quality indicators assign scores to approximations of a Pareto front and are a central tool for benchmarking and optimization in multiobjective optimization. Around a hundred indicators have been proposed in previous work, yet a structured understanding of their properties is largely missing. Following the axiomatic method, we study quality indicators satisfying three desirable properties: Pareto compliance, continuity, and additivity. Pareto compliance is a fundamental requirement from previous work: if an approximation set $B$ is dominated by approximation set $A$, then $A$ should be scored higher. Continuity demands that small changes in the approximation set only lead to small changes in the indicator value. Additivity is a new requirement that specifies how the union of two approximation sets is evaluated, in analogy to the inclusion--exclusion principle. We prove that an indicator satisfies these three properties if and only if it is a sum of measures, each applied to the projection of the dominated region onto the subspace spanned by a subset of the objectives. As both Hypervolume and the integral $R2$ indicator, two of the most prominent quality indicators, satisfy our axioms, this reveals that they are closely related. We further characterize which single-point scoring functions extend to Pareto-compliant additive indicators, and use our characterization to explain how the choice of reference point affects Hypervolume.
\end{abstract}

\section{Introduction}\label{sec:intro}

For many multiobjective optimization tasks, it is infeasible to represent the entire Pareto frontier, as the space of alternatives might be non-discrete or simply too big to explore fully. As such, rather than enumerating all possible Pareto-optimal alternatives, a core goal when solving a Multiobjective Optimization Problem (MOP) is to compute a \emph{Pareto front approximation}, a finite, discrete estimate of the Pareto front \citep{faulkenberg_quality_2010}.
The most popular methods to solve general MOPs are Multiobjective Evolutionary Algorithms (MOEAs), a class of algorithms that rely on generic but effective optimization techniques to calculate Pareto front approximations. Since MOEAs are generally defined on highly abstract and general domains, theoretical performance guarantees are rarely established. Instead, the literature tends to rely on empirical evaluations and benchmarks to evaluate the quality of MOEAs. However, comparing two Pareto front approximations to evaluate MOEAs is a highly non-trivial problem, because different sets may represent varying trade-offs on the Pareto front. This has resulted in a host of evaluation functions and methods \citep{li_quality_2019, audet_performance_2021} whose exact qualities and behavior are often unclear. In short, to evaluate MOEAs, we must address the following question: \emph{Given two Pareto front approximations, which should we prefer?}

A popular approach to this question is to define scalar \emph{Quality Indicators (QIs)}, set-based functions that take a given Pareto front approximation $A$ as input and return a single number rating the \enquote{quality} of the approximation. Such QIs have two main use cases: They are used to compare the performance of algorithms by providing a numerical scale on which to compare MOEAs, and they are integrated into indicator-based MOEAs themselves \citep{falcon-cardona_indicator-based_2020}. 

Many QIs have been proposed. For instance, the survey of \citet{li_quality_2019} lists 100 indicators. Because quality indicators balance evaluation principles differently, the choice of indicator can affect both the conclusions drawn from benchmarks and the solution sets produced by indicator-based optimization \citep{ravber_impact_2017}. 
Yet, a systematic study of the properties of quality indicators is largely missing from the literature. 
One of the few exceptions is the Pareto compliance property, initially proposed by \citet{zitzler_performance_2003}. To define Pareto compliance, let us recall the dominance relation for multiobjective optimization: For alternatives $x, y$, $x$ \emph{dominates} $y$ if $x$ is at least as good as $y$ under every objective, and there is at least one objective in which $x$ outperforms $y$. If a decision maker now finds themselves in the situation of having a choice between two approximation sets of alternatives $A$ and $B$ such that every point $b \in B$ is dominated by some point $a \in A$, it is clearly more desirable to choose from $A$; we say $A$ is \emph{better than} $B$. For any preference the decision maker might hold, the best solution in $A \cup B$ can always be chosen from $A$. Formally, Pareto compliance is defined as follows.

\begin{repeatedaxiom}[Pareto Compliance]
    A quality indicator $I$ is strictly (respectively, weakly) Pareto compliant if $I(A)>I(B)$ (respectively, $I(A)\geq I(B)$) whenever every point of $B$ is weakly dominated by some point of $A$ and at least one point of $A$ is not weakly dominated by any point of $B$.
\end{repeatedaxiom}

However, QIs satisfying strict Pareto compliance are rare. For a long time, essentially the only known indicator satisfying strict Pareto compliance was Hypervolume \citep{zitzler_performance_2003}, which has since established itself as the most popular QI. The Hypervolume $HV(A)$ of an approximation set $A$ measures the volume of the region of points that are dominated by at least one point from $A$ and lie above some carefully chosen reference point. With a reference point strictly below every feasible point in every objective, the region dominated by $A$ has strictly greater volume than the region dominated by $B$ whenever $A$ is better than $B$. Hence $HV(A)>HV(B)$.

But Hypervolume is not perfect. For instance, it is sensitive to the specification of the  reference point \citep{ishibuchi_reference_2017}, and it is hard to compute \citep{bringmann_approximating_2010}. Hence, there has been an ongoing search for Pareto-compliant quality indicators beyond Hypervolume, which has proven to be difficult. For the longest time, the only known strictly Pareto-compliant indicators were variations of Hypervolume \citep{obayashi_hypervolume_2007}, or combinations of Hypervolume with other weakly Pareto-compliant indicators such as $IGD+$ \citep{falcon-cardona_construction_2022, gaspar-cunha_modified_2015}. Only recently has another strictly Pareto-compliant indicator, the integral-$R2$ indicator, established itself \citep{jaszkiewicz_exact_2025, schapermeier_r2_2025}. 
Yet, the relationship between these two indicators remains unclear, as does their place within the broader class of Pareto-compliant QIs. A unified representation of Pareto-compliant indicators would provide a common basis for comparing these two indicators and help identify other ways to construct Pareto-compliant QIs. This motivates our research question.

\begin{quote}
    \textbf{Research Question:} What form can Pareto-compliant indicators take?
\end{quote}

\subsection{Approach \& Contributions}

To tackle this question, we propose a structural approach inspired by the axiomatic method from social choice theory. By formalizing desirable properties of QIs as formally verifiable mathematical axioms, we can analyze the behavior of existing QIs and pinpoint the functional forms of all QIs satisfying these desirable properties. We proceed to use this newly established structure to glean new insights into existing indicators and the construction of new indicators.

\paragraph{Functional Forms for QIs.} In \Cref{sec:characterization} we identify three axioms that Hypervolume and the $R2$-indicator have in common: Pareto compliance, continuity, and additivity. The last of these is a new axiom inspired by Hypervolume. It requires that a QI should value the union of two approximation sets $A \cup B$ as $I(A) + I(B) - I(A \land B)$, where $A \land B$ is the region dominated by both $A$ and $B$. We prove that Hypervolume and $R2$ satisfy all three axioms and characterize the set of all QIs fulfilling these three axioms. Specifically, we show that every indicator satisfying them must be closely related to Hypervolume: A QI satisfies these axioms if and only if it is a sum of unique projected measures: For every set of objectives $S$, we project the dominated region to the subspace spanned by $S$ and determine the mass of the projected region using a measure function.  This reveals that Hypervolume and $R2$ are closely related and provides an explicit description of a large class of Pareto-compliant QIs that has not been captured in the literature.

\paragraph{Constructing Indicators via Scoring Single Points.} Reexamining additivity through a different lens, we observe that enforcing additivity means that a QI is fully determined by its evaluation of single points. Based on this, we introduce the \emph{additive extension}, a method to turn a scoring function of single points into a QI evaluating arbitrary Pareto approximation sets. We then establish necessary and sufficient conditions on scoring functions for their additive extension to yield a Pareto-compliant, continuous indicator. We explain how the additive extension can be used both to derive new quality indicators and to reason about existing ones.

\paragraph{Choice of Reference Point.} We use the aforementioned functional form to explain how the choice of reference point in Hypervolume corresponds to shifting focus from high-dimensional to low-dimensional Hypervolume contributions, which provides new explanations for previously observed behavior of Hypervolume.

\section{Preliminaries}

For a positive integer $d\in \mathbb{N}$, let $[d] \coloneqq \{1, \dots, d\}$. 
We consider a formalized setting of multiobjective optimization: We assume that we are given $d$ nonnegative objective functions $f_1, \dots, f_d$ to be maximized. After applying these functions, every alternative of a MOP can be represented as a point $p \in \R^d_{\geq 0}$. Under this assumption, the origin $\mathbf{0} = (0, \dots, 0)$ is weakly dominated by any solution and therefore acts as a canonical generic lower reference point. An \emph{approximation set} is then a nonempty finite subset $A \subseteq \mathbb{R}^d_{\geq  0}$. We write $\mathcal{F}(\R^d_{\geq 0})$ for the set of nonempty finite subsets of points of $\R^d_{\geq 0}$, i.e., the set of approximation sets.

Framing quality indicators as functions of approximation sets, we formally define a quality indicator (QI) as a function $I: \mathcal{F}(\R^d_{\geq 0}) \to \mathbb{R}_{\geq 0}$ evaluating the quality of an approximation set. We use the convention that larger values of an indicator indicate better quality. We assume $I(\{\mathbf{0}\}) = 0$ for every indicator $I$, i.e., the indicator assigns a score of $0$ to the worst possible approximation set.

For points $x, y \in \mathbb{R}_{\geq 0}^d$ we write $x \geq y$ (resp. $>$) when $x_i \geq y_i$ (resp. $>$) for all $i \in [d]$. If $x \geq y$, we also say that $x$ \emph{weakly dominates} $y$, and write $x \succeq y$. If further $x_i > y_i$ for at least one $i \in [d]$, we say that $x$ \emph{dominates} $y$ and write $x \succ y$. For a subset $X \subseteq  \mathbb{R}^d_{\geq 0}$, we call $x \in X$ \emph{Pareto optimal} if no $y \in X$ dominates $x$, and write $\mathrm{PF}(X)\subseteq X$ for the set of Pareto-optimal points in $X$. We define the \emph{meet} $(x \land y)\in \mathbb{R}_{\geq 0}^d $ of two points $x, y \in \mathbb{R}_{\geq 0}^d$ as the componentwise largest vector weakly dominated by both $x$ and $y$, i.e., $(x \land y)_j = \min\{x_j, y_j\}$ for each $j \in [d]$. Analogously, for $n\geq 1$ vectors $x^{(1)},\dots,x^{(n)}\in\mathbb{R}_{\geq 0}^d$, their meet $\bigwedge_{i=1}^n x^{(i)}$ is the vector whose $j$-th coordinate is $\min_{i\in[n]} x^{(i)}_j$ for each $j\in[d]$. The \emph{dominated region} of a point $x \in \mathbb{R}_{\geq 0}^d$ is the closed box $D(x) \coloneqq \{y \in \mathbb{R}_{\geq 0}^d \mid x \succeq y \succeq 0\}$.

Following \citet{zitzler_performance_2003}, we say that a set $A$ is \emph{better} than a set $B$ if every $b \in B$ is weakly dominated by some $a \in A$, and there exists an $a \in A$ that is not weakly dominated by any $b \in B$. Equivalently, $A$ is better than $B$ if and only if $D(A) \supsetneq D(B)$. We extend the meet operation to approximation sets by defining $A \land B \coloneqq \{a \land b \mid a \in A, b \in B\}$ as the union of all pairwise meets of elements $a \in A$ and $b \in B$. The \emph{dominated region} of a set $A \subseteq \mathbb{R}_{\geq 0}^d$ is given by $D(A) \coloneqq \{y \in \mathbb{R}_{\geq 0}^d \mid \exists a \in A : 0 \leq y \leq a\} = \bigcup_{a \in A} D(a)$. In other words, $D(A)$ is the set of all nonnegative vectors weakly dominated by some $a \in A$. Note that these definitions align such that $D(A \land B) = D(A) \cap D(B)$.

To measure distances between approximation sets, we will use the Hausdorff set distance $d_H$.
Intuitively, two sets $A, B\subseteq \mathbb{R}^d_{\geq  0}$ are close if every point $a \in A$ is close to a point $b \in B$ and vice versa. Formally,
\[
    d_H(A,B) \coloneqq \max\left\{
        \max_{a\in A}\min_{b\in B}\lVert a-b\rVert_2,
        \max_{b\in B}\min_{a\in A}\lVert b-a\rVert_2
    \right\},
\]
where $\lVert\cdot\rVert_2$ denotes the Euclidean norm.

\subsection{Studied Quality Indicators}

In this section, we define Hypervolume and the integral $R2$-Indicator.

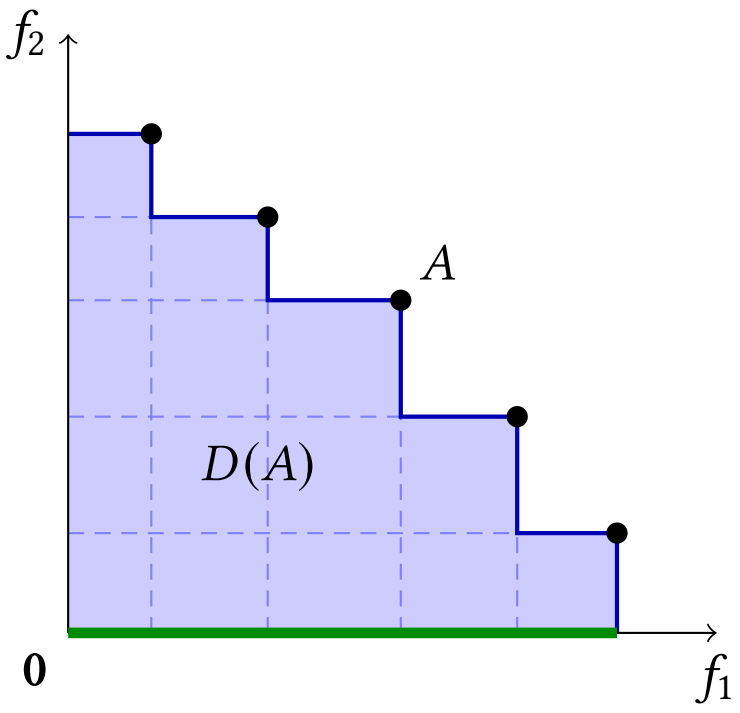
\begin{figure}
    \centering
    \begin{tikzpicture}[
    scale=1.1,
    font=\small,
    point/.style={circle, fill=black, inner sep=0pt, minimum size=4pt},
]

    \fill[blue!20]
        (0,0) -- (0,3.0) -- (0.5,3.0) -- (0.5,2.5) -- (1.2,2.5) -- (1.2,2.0)
        -- (2.0,2.0) -- (2.0,1.3) -- (2.7,1.3) -- (2.7,0.6) -- (3.3,0.6)
        -- (3.3,0) -- cycle;

    \foreach \x/\y in {0.5/3.0, 1.2/2.5, 2.0/2.0, 2.7/1.3, 3.3/0.6} {
        \draw[blue!50, densely dashed, thin] (\x,0) -- (\x,\y);
        \draw[blue!50, densely dashed, thin] (0,\y) -- (\x,\y);
    }

    \draw[blue!70!black, thick]
        (0,3.0) -- (0.5,3.0) -- (0.5,2.5) -- (1.2,2.5) -- (1.2,2.0)
        -- (2.0,2.0) -- (2.0,1.3) -- (2.7,1.3) -- (2.7,0.6) -- (3.3,0.6)
        -- (3.3,0);

    \draw[->] (0,0) -- (3.9,0) node[below] {$f_1$};
    \draw[->] (0,0) -- (0,3.6) node[left] {$f_2$};

    \draw[green!55!black, line width=2pt] (0,0) -- (3.3,0);

    \node[below left] at (0,0) {$\mathbf{0}$};

    \foreach \x/\y in {0.5/3.0, 1.2/2.5, 2.0/2.0, 2.7/1.3, 3.3/0.6} {
        \node[point] at (\x,\y) {};
    }
    \node[above right] at (2.0,2.0) {$A$};

    \node at (1.15,1.0) {$D(A)$};
\end{tikzpicture}
    \caption{An approximation set $A$ for a two-objective optimization problem. The shaded region is $D(A)$, and its area is the Hypervolume $HV(A)$. The green segment shows the projection of $D(A)$ onto the $f_1$-axis.}
    \label{fig:hypervolume}
\end{figure}

\paragraph{Hypervolume.} We write $\Vol^d(S)$ for the standard $d$-dimensional Lebesgue measure of a set $S \subseteq \R^d$ and omit $d$ from this notation if it is clear from context. Given an approximation set $A \subseteq \R^d_{\geq 0}$, its Hypervolume $HV(A)$ is the volume of its dominated region \citep{zitzler_performance_2003},
\[ HV(A) = \Vol(D(A)).\]
\Cref{fig:hypervolume} shows an example in two dimensions.

To assign different weights to different regions of the objective space, \citet{obayashi_hypervolume_2007} have also defined \emph{weighted Hypervolume} variants, where we integrate a nonnegative measurable density function $f: \R^d_{\geq 0} \to \R_{\geq 0}$ over $D(A)$ instead, which we denote by \[ HV_f(A) = \int_{D(A)} f(x) \,\mathrm{d}x.\]
Note that if we set $f = 1$ to be the constant function with value one, then this yields ordinary Hypervolume.  Weighted Hypervolume is weakly Pareto compliant because $D(B)\subseteq D(A)$ whenever $A$ is better than $B$, and the integral of a nonnegative function is monotone under set inclusion.

\paragraph{$R2$-Indicator.} The $R2$ indicator was first proposed by \citet{hansen_evaluating_1998} to evaluate the quality of approximation sets. We will primarily consider its integral variant using the Chebyshev scalarization function as studied by \citet{jaszkiewicz_exact_2025} and \citet{schapermeier_r2_2025}. It is classically defined with respect to an ideal point, which we fix at $\mathbf{1} = (1, \dots, 1) \in \R^d$ in this work. Let $\Delta^{d-1} = \{ w \in \R^d \mid w_i \geq 0, \sum_{i=1}^{d} w_i = 1\}$ be the unit simplex in $\R^d$, with uniform probability measure $\nu$. For each weight vector $w \in \Delta^{d-1}$ we define the Chebyshev scalarization cost function $c_w: [0,1]^d \to \R_{\geq  0}, a \mapsto \max_{i \in [d]} w_i \cdot (1 - a_i)$.  
For any weight vector $w$, we take the minimum cost over $a\in A$ and integrate over all $w$. Additionally, to align with our \enquote{larger is better} convention for QIs, we subtract this value from $c_w(\mathbf{0})$.
\[
    R2(A) = \int_{\Delta^{d-1}}\left(c_w(\mathbf{0})-\min_{a \in A}c_w(a)\right)\,\mathrm{d}w.
\]
The $R2$-indicator fulfills strict Pareto compliance within its domain, because the Chebyshev scalarization function satisfies the following desirable property: For any $A$ and every point $a^* \in PF(A)$, there exists a weight vector $w$ such that $\argmin_{a \in A} c_w(a) = \{a^*\}$ \citep{helfrich_analysis_2023}. This means that every point $a \in PF(A)$ can be characterized by a weight vector for which it is optimal. Pareto compliance then follows because we average over all weight vectors \citep{jaszkiewicz_exact_2025, schapermeier_r2_2025}.

\section{Characterizations} \label{sec:characterization}

We study three properties of quality indicators: Pareto compliance, continuity, and additivity. We will describe a class of indicators with a particular functional form and show that an indicator is in this class if and only if it fulfills the three properties.

\subsection{Axioms} \label{sec:axioms}

We start by formulating three requirements on how a quality indicator scores approximation sets. Pareto compliance describes how scores respond to improvements under dominance, continuity governs how they respond to small perturbations, and additivity determines how scores combine when sets are joined.

First, we restate Pareto compliance \citep{zitzler_performance_2003, li_quality_2019}:
\begin{axiom}[Pareto Compliance]
    \label{ax:pareto-compliance}
    A quality indicator $I$ is \emph{weakly Pareto compliant} if for any two approximation sets $A, B$ it holds that $I(A) \geq I(B)$ whenever $A$ is better than $B$. Similarly, $I$ is \emph{strictly Pareto compliant} if $I(A) > I(B)$ whenever $A$ is better than $B$.
\end{axiom}
Pareto compliance connects an indicator's scores to the dominance relation fundamental to MOO. If $A$ is better than $B$, then under the traditional view of the dominance relation in MOO, there is no reason to consider set $B$ over set $A$. A weakly Pareto-compliant indicator will then never assign $A$ a lower score. Strict Pareto compliance strengthens this requirement by enforcing that this improvement is reflected in a strictly higher score for $A$.

Pareto compliance by itself does not imply that the indicator is well-behaved, beyond its alignment with the better relation. We capture one possible notion of well-behavedness in the axiom of continuity, which requires small changes in the indicator value under sufficiently small perturbations of an approximation set. Continuity is intuitively desirable, since if a QI were highly discontinuous, its scores would be difficult to interpret in benchmarks and would cause instability during optimization. Two approximation sets may be almost identical but have wildly differing evaluations under such a discontinuous QI.

\begin{axiom}[Continuity]
    A quality indicator $I$ is \emph{continuous} if, for every nonempty finite approximation set $A$ in the domain of $I$ and every sequence of nonempty finite approximation sets $(A_n)_{n\geq1}$ in its domain,
    \[
        d_H(A_n,A)\to0 \quad\Longrightarrow\quad I(A_n)\to I(A).
    \]
\end{axiom}

Finally, we introduce a new axiom, additivity. Identifying the structure of compliant QIs based on Pareto compliance and continuity alone is difficult: there are many nontrivial and different weakly Pareto-compliant and continuous QIs \citep{li_quality_2019, falcon-cardona_construction_2022} with no clear path to deriving joint structure. Additivity provides us with the necessary additional structure.

Additivity provides a natural method to evaluate the combination of two approximation sets. Suppose we are given sets $A$ and $B$, as well as their evaluations $I(A)$ and $I(B)$ under a quality indicator $I$. What should be the value of $I(A \cup B)$? A grounded way to do this is to set $I(A \cup B) \coloneqq I(A) + I(B) - I(A \land B)$. By subtracting $I(A \land B)$, we avoid double counting the part of the objective space both $A$ and $B$ dominate.
\begin{axiom}[Additivity]
    A quality indicator $I$ satisfies additivity if, for all nonempty finite approximation sets $A,B$ in its domain, $I(A \cup  B) = I(A) + I(B) - I(A \land B)$.
\end{axiom}
In \Cref{sec:single} we build upon additivity and discuss further impacts of additivity on QIs. We proceed to conclude this section by showing that these assumptions on QIs are meaningful: Both Hypervolume and the $R2$-indicator satisfy all three axioms.

\begin{restatable}{proposition}{propqiaxioms}\label{obs:hv-r2-axioms}
    Hypervolume and the integral $R2$-Indicator satisfy weak Pareto compliance, continuity, and additivity on nonempty finite subsets of $[0,1]^d$.
\end{restatable}
\begin{proof}[Proof sketch]
    The full proof of this claim can be found in Appendix \ref{app:hv-r2}. The Pareto compliance of both indicators is well-known and discussed in the literature \citep{zitzler_performance_2003,jaszkiewicz_exact_2025}. Proofs for continuity can be derived by standard techniques, as both indicators consist of compositions of continuous operators.

The additivity of Hypervolume follows from the fact that volume satisfies the equation $\Vol(A \cup B) = \Vol(A) + \Vol(B) - \Vol(A \cap B)$, with additivity then following from $D(A) \cap D(B) = D(A \land B)$.

For $R2$, write $c_w(A)=\min_{a\in A}c_w(a)$ for the minimum scalarization cost at weight $w$. Then
\begin{align*}
    c_w(A \cup B) &=\min\{c_w(A),c_w(B)\}, \\
    c_w(A\land B) &=\max\{c_w(A),c_w(B)\}.
\end{align*}
These identities then give additivity for each individual $c_w$, which is maintained through the integral.
\end{proof}

This raises two questions: which other indicators satisfy these three axioms, and what do such indicators have in common?
We will answer both of these questions by characterizing the structure of such QIs.

\subsection{A Functional Form for Pareto-compliant, Continuous, and Additive Indicators}

In this section we present our main result, a representation theorem in which we identify all weakly Pareto-compliant, continuous, and additive QIs as \emph{projected-measure indicators}.
Recall that for an approximation set $A$, Hypervolume returns the volume of the dominated area $D(A)$. Our class of projected measure indicators generalizes this idea in two ways: First, rather than only measuring the full-dimensional volume of the entire set $D(A)$, we are allowed to separately consider any subset of indices $S \subseteq [d]$ of the objectives, project the dominated area onto the $|S|$-dimensional subspace spanned by these coordinate axes, and then measure the $|S|$-dimensional volume of the projection. We may also arbitrarily sum up these \emph{projected} volumes. Second, we are not restricted to measuring classical geometric volume, but are instead allowed to apply an arbitrary \emph{measure} $\mu_S$ on each of the subspaces defined by an index set $S$, where a \emph{measure} is a classical mathematical concept generalizing the notion of volume or mass. Looking at the example in \Cref{fig:hypervolume}, we can apply a measure to the entire area and also apply separate measures to the projections of $D(A)$ onto the $x$- and $y$-axes. The formal definition is as follows.

\begin{definition}[Projected-measure indicator]\leavevmode\par
    We call a $d$-dimensional indicator $I$ a \emph{projected-measure indicator} if there exist measures $(\mu_S)_{\emptyset\neq S\subseteq[d]}$ satisfying the conditions below such that, for every nonempty finite approximation set $A\subseteq\mathbb{R}_{\geq0}^d$,
    \[
        I(A) = \sum_{\emptyset \neq S \subseteq [d]} \mu_S(D_S(A)),
    \]
    where each $\mu_S$ is a Borel measure on $\mathbb{R}_{\geq 0}^S$, finite on bounded boxes, and $D_S(A)$ is the projection of $D(A)$ to the components in the index set $S$. In addition, we require that each $\mu_S$ assigns no mass to any axis-aligned hyperplane; explicitly,
    \(
        \mu_S\bigl(\{x \in \mathbb{R}_{\geq 0}^S : x_i=t\}\bigr)=0
    \) for every $i\in S$ and $t\geq0$.
\end{definition}
We denote the class of projected-measure indicators by $\mathcal{I}_{\mathrm{pm}}$.
In this definition, a Borel measure $\mu_S$ is the aforementioned generalization of volume. In particular, every nonnegative integrable function $f:\R^d_{\geq 0} \to \R_{\geq 0}$ yields a measure on $\R_{\geq 0}^d$ via $\mu_f(A) = \int_A f(x) \mathrm{d}x$. As such, $\mathcal{I}_{\mathrm{pm}}$ includes not only Hypervolume, but also the weighted variants discussed by \citet{obayashi_hypervolume_2007} and \citet{emmerich_reference_2014}. The condition $\mu_S\bigl(\{x \in \mathbb{R}_{\geq 0}^S : x_i=t\}\bigr)=0$ acts as a regularity condition on each of the $\mu_S$: the measure of a box varies continuously with its endpoints.

Let us give an example of a canonical subclass of $\mathcal{I}_{\mathrm{pm}}$ in dimension $d = 2$. If we set $\mu_S = \alpha_S \cdot \Vol^{|S|}$ for each nonempty $S \subseteq [2]$ and some $\alpha_S \geq 0$, we can write out the sum explicitly as
\begin{equation}
    I(A)=\alpha HV(A)+\beta\max_{a\in A}a_1+\gamma\max_{a\in A}a_2, \quad \alpha,\beta,\gamma\geq0. \label{eqn:example}
\end{equation}
Here $HV(A)$ is the two-dimensional volume, $\max_{a \in A} a_1$ is the volume after projecting only to the first component, and $\max_{a \in A} a_2$ is the volume after projecting to the second component. 
The first term measures the dominated area, while the other two measure the best value attained in each objective.

From here we derive our main structural result. It states that an indicator satisfies weak Pareto compliance, continuity and additivity if and only if it is a projected-measure indicator.

\begin{restatable}[Characterization of projected-measure indicators]{theorem}{thmhypmeasure}\label{thm:hypmeasure}
    A $d$-dimensional quality indicator $I$ on $\mathcal{F}(\mathbb{R}_{\geq0}^d)$ is a projected-measure indicator if and only if it satisfies continuity, weak Pareto compliance, and additivity. When these conditions hold, the component measures $\mu_S$ are uniquely determined by $I$.
\end{restatable}

\begin{proof}[Proof Sketch] We only outline the proof here and give the full proof in Appendix \ref{app:sec:characterization}. To show the statement, we need to show that any projected-measure indicator satisfies the three axioms and the converse. The forward direction is straightforward: Pareto compliance and additivity follow from basic properties of measures, while continuity follows from the condition on axis-aligned hyperplanes. Since all axioms are maintained under finite sums, the combined indicator will satisfy all axioms.

    For the other direction, we start with a quality indicator $I$ satisfying all three axioms. To show that $I$ is a projected-measure indicator, we must show that we can decompose it into the $\mu_S$ as prescribed by the class. For each nonempty $S\subseteq[d]$, let $I_S$ be the restriction of $I$ to the coordinates indexed by $S$: for a nonempty finite set $A\subseteq\R_{\geq0}^S$, $I_S(A)$ is the score that $I$ assigns after padding each point of $A$ with zeros for all indices not in $S$.
For $v\in\R_{\geq0}^S$ and $i\in S$, write $v_i^\downarrow\in\R_{\geq0}^S$ for the vector obtained by setting coordinate $i$ of $v$ to zero. We define $h_S^I:\R_{\geq0}^S\to\R$ by
\[
    h_S^I(v)=I_S(\{v\})-I_S(\{v_i^\downarrow\mid i\in S\}).
\]
The subtraction ensures that only the $|S|$-dimensional contribution influences $h_S^I$. For example, in two dimensions, additivity and $I(\{\mathbf{0}\})=0$ give
\[
    h_{\{1,2\}}^I(x,y)=I(\{(x,y)\})-I(\{(x,0)\})-I(\{(0,y)\}).
\]
For the example $I(A)=\alpha HV(A)+\beta\max_{a\in A}a_1+\gamma\max_{a\in A}a_2$ above, this gives $h_{\{1\}}^I(x)=\beta x$, $h_{\{2\}}^I(y)=\gamma y$, and $h_{\{1,2\}}^I(x,y)=\alpha xy$.

In Appendix~\ref{app:sec:characterization}, we use the Lebesgue--Stieltjes existence result in \Cref{cor:lebesgue-stieltjes} to construct a measure $\mu_S$ such that $h_S^I(v)=\mu_S(\prod_{i\in S}[0,v_i])$ for every $v\in\R_{\geq0}^S$. These box masses uniquely determine $\mu_S$.
\end{proof}

We further specialize this result in \Cref{cor:strict} to indicators satisfying strict Pareto compliance rather than just weak Pareto compliance. The interpretation of this refinement is intuitive: Every measure $\mu_S$ must assign positive weight to every $\lvert S\rvert$-dimensional box with positive side lengths. For example, the indicator presented in \cref{eqn:example} satisfies strict Pareto compliance exactly when $\alpha, \beta, \gamma > 0$, because volume increases whenever we increase any side length of a full-dimensional box, and we use volume for all possible subsets exactly when the coefficients are strictly larger than $0$. This also explains the lack of strict Pareto compliance of Hypervolume with its reference point at $\mathbf{0}$ as we defined it, because we fail to account for low-dimensional improvements of volume.

\begin{restatable}[Characterization of strict Pareto compliance]{corollary}{corstrict}\label{cor:strict}
    A quality indicator $I$ satisfies strict Pareto compliance, continuity, and additivity if and only if $I\in\mathcal{I}_{\mathrm{pm}}$ and, for every nonempty $S\subseteq[d]$, its component measure $\mu_S$ satisfies
    \[
        \mu_S\left(\prod_{i\in S}(u_i,v_i]\right)>0
        \qquad\text{for all }u,v\in\mathbb{R}_{\geq0}^S
        \text{ with }u<v.
    \]
    In other words, each $\mu_S$ assigns positive mass to every box with positive side lengths.
\end{restatable}

\begin{proof}[Proof sketch] See Appendix~\ref{app:sec:characterization} for the full proof.
    Establishing that a projected-measure indicator satisfies strict Pareto compliance if it satisfies the conditions prescribed by \Cref{cor:strict} is a straightforward calculation. For the converse, we know that strict Pareto compliance is a stronger assumption than weak Pareto compliance. We can therefore use the representation given by \Cref{thm:hypmeasure}. Now we suppose that $\mu_S$ assigns no weight to some box $Q \subseteq \mathbb{R}_{\geq 0}^S$. If we let $u$ be the corner of $Q$ furthest from the origin, and $O$ be the set of all other corners of $Q$, we can show that $I$ evaluates the sets $U = \{\hat{u}\}$ and $\hat{O} = \{\hat{o} \mid o \in O\}$ equally, where for $x \in \R_{\geq 0}^S$, $\hat{x} \in \R_{\geq 0}^d$ is the vector where we set every component not in $S$ to $0$. But this violates strict Pareto compliance, because $\hat{u}$ strictly dominates all of the $\hat{o}$.
\end{proof}

Note that all three axioms used in the characterization are \emph{independent} for $d \geq 2$. This means that we can find indicators satisfying any two of these axioms, but not the third one. One established indicator that satisfies weak Pareto compliance and continuity but fails additivity is $IGD+$ \citep{gaspar-cunha_modified_2015}. One drawback of  $IGD+$ is that it requires a reference set for the Pareto front. If we only specify a single reference point, $IGD+$ often fails to respond to improvements of an approximation set. For details on these examples, see Appendix \ref{app:independence}.

\Cref{thm:hypmeasure} has significant implications for the current landscape of Quality Indicators. For one, it sheds new light on the $R2$-Indicator. This indicator has enjoyed much of its recent attention because it satisfies strict Pareto compliance and appears to offer an alternative to Hypervolume \citep{schapermeier_r2_2025, jaszkiewicz_exact_2025, emmerich_computing_2026}.
\Cref{thm:hypmeasure} shows that this apparent independence is true only at first glance; Hypervolume and $R2$ are closely related, as both admit projected-measure representations on their respective domains (see Appendix~\ref{app:hv-r2} for the restriction to the unit cube) and thus both end up measuring the dominated region in a specific way. This is particularly noteworthy for $R2$, which \citet{jaszkiewicz_exact_2025} argue is based on preference modeling rather than geometric reasoning. Investigating the concrete representation for the $R2$ indicator which we derive from \Cref{thm:hypmeasure} is a promising direction for future work.

Furthermore, for the purposes of indicator design, \Cref{thm:hypmeasure} offers a meaningful extension to the class of weighted Hypervolume indicators by \citet{obayashi_hypervolume_2007}. Through identifying the projected component measures as design parameters, we increase the space of possibilities to adjust a QI to a decision maker's preferences. For instance, it is now possible to heavily weight one-dimensional measures to emphasize excellence in one single objective over decent performance in many objectives.

\section{Implications of the characterization} \label{sec:impact}

We proceed to discuss two other takeaways from the previous section. In \Cref{sec:single}, we discuss the potential use of additivity, by using it to analyze and construct Quality Indicators just from the way they score single points. We then conclude with \Cref{sec:reference}, where we discuss the relation between projected measures and the choice of reference point for Hypervolume \citep{ishibuchi_reference_2017}.

\subsection{Additivity and Single-Point Scoring Functions}\label{sec:single}

We start with a fundamental implication of additivity: If an indicator satisfies additivity, its values are fully determined by the scores it assigns to individual points. For $n\geq2$, by splitting up a set $A = \{a_1, \dots, a_n\}$ of $n$ distinct points as $A = (A \setminus \{a_n\}) \cup \{a_n\}$, we can use additivity to derive
\[
    I(A) = I(A \setminus \{a_n\}) + I(\{a_n\}) - I((A \setminus \{a_n\}) \land \{a_n\}),
\]
where every set in this sum is a set with at most $n-1$ points. Repeated application of this idea reduces all terms to singleton sets, resulting in a formula with the same alternating-sum structure as the inclusion-exclusion formula in combinatorics.

\begin{restatable}{lemma}{lemadditive}\label{lem:additive}
    Let $I$ be an additive quality indicator. For any points $x^{(1)}, \dots, x^{(n)} \in \R^d_{\geq 0}$, with $n \geq 1$, let $A = \{x^{(1)}, \dots, x^{(n)}\}$. Then
    \[
        I(A) = \sum_{\emptyset \neq S \subseteq [n]} (-1)^{|S|+1} I\left(\left\{\bigwedge_{j \in S} x^{(j)}\right\}\right).
    \]
\end{restatable}

Because reasoning about the evaluations of arbitrary approximation sets can be difficult, \Cref{lem:additive} suggests a different approach. First establish additivity, then examine how the QI scores singleton sets. Constructing a new QI also becomes much simpler if we enforce additivity. We only need to specify how it scores single points. Additivity then determines how it scores arbitrary approximation sets.

 In the following we let $g:\R^d_{\geq 0} \to \R_{\geq 0}$ with $g(\mathbf{0}) = 0$ be a function evaluating single points. Following \Cref{lem:additive} we define the \emph{additive extension} $I_g$ of $g$ by setting its evaluation for all approximation sets $A = \{a^{(1)}, \dots, a^{(n)}\}$ as
\begin{equation}\label{eq:single-extension}
    I_g(A)\coloneqq\sum_{\emptyset\neq J\subseteq[n]}
        (-1)^{|J|+1}g\left(\bigwedge_{j\in J}a^{(j)}\right).
    \end{equation}

 To start with, we make a few fundamental observations: $I_g$ is constructed in such a way that the resulting indicator always satisfies additivity, and if $g$ is continuous, so is $I_g$ if there is any upper bound on the considered number of points. We formalize this result in the following proposition.

\begin{restatable}[Properties of the additive extension]{proposition}{propeasysingle}\label{prop:easysingle}
    The function $I_g$ is the unique real-valued additive extension of $g$, with $I_g(\{x\})=g(x)$ and $I_g(\{\mathbf{0}\})=0$. If $g$ is continuous, then for each fixed $N \geq 1$, $I_g$ is continuous on the family of approximation sets with cardinality at most $N$.
\end{restatable}
The full proof of \Cref{prop:easysingle} can be found in Appendix~\ref{app:sec:single}. Given that \Cref{prop:easysingle} indicates well-behavedness of the additive extension, one might think that constructing a new indicator satisfying all three desirable axioms becomes comparatively easy: Find an evaluation function $g$ for single points, and derive the indicator $I_g$ from it. It would be intuitive to assume that a monotonic $g$ would result in a weakly Pareto-compliant indicator, since the converse must be true. If $g$ is not monotonic, then weak Pareto compliance is already violated on single points. However, monotonicity by itself is not enough. It can happen that $g$ is monotonic, yet $I_g$ fails to satisfy weak Pareto compliance, as shown by the following example.

\begin{example}[Monotone singleton scores need not preserve weak Pareto compliance]\label{ex:single-monotonicity}
    \normalfont
    In three dimensions, define
    \[
        g(p)=\min\left\{1,\max\left\{0,\sum_{i=1}^3p_i-3\right\}\right\}.
    \]
    This function is coordinatewise nondecreasing, satisfies $g(\mathbf{0})=0$, and is continuous. Consider
    \begin{align*}
        A=\{a^{(1)},a^{(2)}\}=\{(2,2,1),(2,1,2)\}, \\
        \qquad
        B=\{b^{(1)},b^{(2)}\}=\{(1,2,1),(1,1,2)\}.
    \end{align*}
    The set $A$ is better than $B$: each $a^{(i)}$ dominates $b^{(i)}$, and no point of $B$ weakly dominates either point of $A$. However,
    \begin{align*}
        I_g(A)
        &=g(2,2,1)+g(2,1,2)-g(2,1,1)=1,\\
        I_g(B)
        &=g(1,2,1)+g(1,1,2)-g(1,1,1)=2.
    \end{align*}
    Hence $I_g$ fails weak Pareto compliance.
\end{example}

 We can interpret this monotonicity failure as follows: For two points $a, b \in \R^d_{\geq 0}$, additivity imposes $I_g(\{a, b\}) = I_g(\{a\}) + I_g(\{b\}) - I_g(\{a \land b\})$. But now note that monotonicity does not constrain how big the difference $I_g(\{a\}) - I_g(\{a \land b\})$ might be. If $a \leq a'$, then there is no guarantee that $I_g(\{a\}) - I_g(\{a \land b\}) \leq I_g(\{a'\}) - I_g(\{a' \land b\})$ for any $b$, causing the above failure of Pareto compliance.

 Adding the condition $I_g(\{a\}) - I_g(\{a \land b\}) \leq I_g(\{a'\}) - I_g(\{a' \land b\})$ would enforce weak Pareto compliance for sets of size up to $2$, but overall, this condition would still not yield Pareto compliance for arbitrary approximation sets. To derive full Pareto compliance, we need to account for all higher-order alternating sums that can occur for sets of size $n$. In the following theorem we establish the exact conditions on $g$ that yield a weakly Pareto-compliant $I_g$. Note that the conditions resemble the alternating sums used in the proof of \Cref{thm:hypmeasure}.

\begin{restatable}[Singleton characterization of weak Pareto compliance]{theorem}{thmpointchar}\label{thm:pointchar}
    Let $g:\R_{\geq0}^d\to\R_{\geq0}$ satisfy $g(\mathbf{0})=0$, and let $I_g$ be its additive extension as defined in \Cref{eq:single-extension}. The following conditions are equivalent:
    \begin{enumerate}
        \item $I_g$ is weakly Pareto compliant.
        \item For every $m\geq1$ and points $x,b^{(1)},\dots,b^{(m)}\in\R_{\geq0}^d$,
        \begin{equation}\label{eq:single-alternating}
            \sum_{J\subseteq[m]}(-1)^{|J|}
                g\left(x\land\bigwedge_{j\in J}b^{(j)}\right)\geq0,
        \end{equation}
        where the term indexed by $J=\emptyset$ is $g(x)$.
    \end{enumerate}
    Under these conditions, $I_g$ is nonnegative and hence a quality indicator. It satisfies weak Pareto compliance, continuity, and additivity if and only if $g$ is also continuous.
\end{restatable}
The full proof of \Cref{thm:pointchar} is located in Appendix~\ref{app:sec:single}. To see \Cref{thm:pointchar} in action, consider the following three examples of single-point scoring functions, all of which result in additive, weakly Pareto-compliant indicators.
 
\begin{example}[Product, sum, and minimum singleton scores]
    \normalfont
    Each of the following functions $g$ yields an additive, continuous, weakly Pareto-compliant indicator. To see that the stated $I_g$ is $g$'s additive extension, recall that once an additive indicator agrees with $g$ on single points, \Cref{prop:easysingle} tells us that it must be $I_g$.
    \begin{enumerate}
        \item For $g(x)=\prod_{i=1}^d x_i$, we recover ordinary Hypervolume:
        \[
            I_g(A)=HV(A),
        \]
        as the volume of a box $D(x)$ is exactly $\prod_i x_i$.

        \item For $g(x)=\sum_{i=1}^d x_i$, the resulting indicator sums the best value attained in each objective:
        \[
            I_g(A)=\sum_{i=1}^d\max_{a\in A}a_i.
        \]
        Indeed, this corresponds to just the sum of components on single points.

        \item  For $g(x)=\min_{i\in[d]}x_i$, we score each point by its worst objective and take the best such score in the set:
        \[
            I_g(A)=\max_{a\in A}\min_{i\in[d]}a_i.
        \]
        On single points, both evaluate a point by its minimum coordinate.
    \end{enumerate} 
    One can check that all of these singleton evaluations satisfy the conditions of \Cref{thm:pointchar}.  The derived QIs therefore show that all three examples satisfy weak Pareto compliance, continuity, and additivity, without having to reason about the evaluation of arbitrary point sets.
\end{example}

Specifying how single points should be evaluated is easier than specifying how full approximation sets should be evaluated. If the function on single points fulfills the criteria of \Cref{thm:pointchar}, this immediately results in a full QI with desirable properties.

\Cref{thm:hypmeasure} also helps explain which features of an approximation set determine its score. A single point $a \in \R^d_{\geq 0}$ dominates the box $[0, a_1] \times \dots \times [0,a_d]$, and for every nonempty subset $S$ of the objectives, this box projects to $\prod_{i\in S}[0,a_i]$, which is then measured by $\mu_S$. For a larger approximation set, $\mu_S$ then measures the union of the projected boxes of its points. For example, when $g(a)=\sum_{i=1}^d a_i$, only the one-dimensional projections contribute to $g$. The union on any axis $i$ is the interval $[0,\max_{a\in A}a_i]$, so each objective only contributes its best attained value. This explains why $I_g(\{(1,0),(0,1)\}) = I_g(\{(1, 1)\})$ even though the second set is better than the first one.

However, do note that verifying whether the condition presented in \Cref{thm:pointchar} holds is already non-trivial for just these examples we provided above, so it might still require a significant effort to find a good scoring function on single points. It would be of interest for future work to find simpler sufficient conditions implying the assumptions needed by \Cref{thm:pointchar} to simplify the search for suitable scoring functions.

 \subsection{Choice of Reference Point} \label{sec:reference}
 
 How the choice of reference point for Hypervolume affects its evaluation and the results of indicator-based MOEAs is a much-discussed topic \citep{ishibuchi_reference_2017, auger_theory_nodate, friedrich_multiplicative_2013, cao_using_2015}, with \citet{cao_using_2015} examining how the reference point affects comparisons between Pareto fronts. 
 This question of reference point selection has been discussed from both theoretical \citep{auger_theory_nodate, brockhoff_optimal_2010, friedrich_multiplicative_2013} and empirical \citep{ishibuchi_reference_2017} perspectives. \Cref{thm:hypmeasure} offers another perspective by showing that choosing a reference point corresponds to a weighting of the projected measures described by $\mathcal{I}_{\mathrm{pm}}$.

 Recall that traditionally the Hypervolume of a set $A$ is defined with respect to a reference point $r \in \R^d$ that is dominated by every point in $A$. The Hypervolume is then defined as the volume of $D_r(A) = \{x \in \R^d \mid \exists a \in A: r \leq x \leq a\}$. To arrive at our new interpretation of the impact of reference point specification, we employ \Cref{thm:hypmeasure}.

For now, start with the reference point $r = \mathbf{0}$. Consider a singleton point set $A = \{a\} \subseteq \R^d_{\geq 0}$. The Hypervolume of $A$ with respect to the reference point $0$ is given by
\[HV(A) = \prod_{i = 1}^d a_i. \]
If we now move the reference point to $(-\varepsilon, \dots, -\varepsilon) \in \R^d$ for some $\varepsilon > 0$, then the Hypervolume of $\{a\}$ is given by
\begin{equation}\label{eq:shifted-hypervolume}
    \begin{aligned}
        \prod_{i = 1}^d (a_i + \varepsilon)
            &= \sum_{S \subseteq [d]} \varepsilon^{d - |S|} \prod_{i \in S} a_i \\
            &= \sum_{S \subseteq [d]} \varepsilon^{d - |S|} HV_S(A),
    \end{aligned}
\end{equation}
where $HV_S(A)$ is the $|S|$-dimensional hypervolume of the projection of $A$ onto the coordinates in $S$, with $HV_\emptyset(A)=1$. By additivity, the same sum gives the shifted hypervolume of any nonempty finite approximation set. Now, consider what happens when we make the reference point much worse than the alternatives in $A$ by letting $\veps \to \infty$. As $\varepsilon$ grows, the coefficients $\varepsilon^{d-|S|}$ grow fastest for small $|S|$, so hypervolume comparisons are primarily determined by low-dimensional terms. The converse holds when we let $\varepsilon \to 0$. As the reference point approaches $\mathbf{0}$, the term $HV_{[d]}$ dominates, and the indicator is determined by the high-dimensional term. Intuitively, if the low-dimensional terms dominate, the indicator gives greater weight to improvements in individual objectives. On the other hand, if the high-dimensional terms dominate, the emphasis shifts to joint improvements: A one-dimensional improvement may not change the full-dimensional Hypervolume at all, while small improvements in several coordinates get multiplied in the evaluation function.

This viewpoint also explains much of previously observed behavior: \citet{auger_theory_nodate} prove that for two-dimensional MOPs, a hypervolume-maximizing subset of the Pareto front with $\mu$ points must include the two outermost points if the reference point is small enough. \citet{ishibuchi_reference_2017} report similar behavior in three dimensions. They observe that the smaller the reference point gets, the more points on the boundary are included in the hypervolume-maximizing subsets of size $\mu$. This fits well with our interpretation above. If the reference point is small, we emphasize the low-dimensional $HV_S$ terms. Points on the outside of the Pareto front are the points that tend to maximize the contributions to only a few objectives. Thus, the contribution to Hypervolume of these outside points will be emphasized when the reference point is small enough. Conversely, if the reference point is large, then these points may never contribute to the full-dimensional volume and hence be ignored by Hypervolume completely.

In addition, \Cref{cor:strict} provides an additional explanation for why Hypervolume only satisfies strict Pareto compliance when the reference point is strictly smaller than any point in the domain. If not, we can interpret the representation above such that at least one of the terms in the sum is 0, at which point the criteria of \Cref{cor:strict} are not satisfied anymore. Hence, strict Pareto compliance is not satisfied.

\section{Related Work}

In their surveys, \citet{li_quality_2019} and \citet{audet_performance_2021} compare quality indicators in terms of criteria such as convergence, uniformity, and spread. \citet{ravber_impact_2017} show that the choice of indicator can change which algorithms come out ahead in a comparison.

Axiomatic approaches are rarely taken to study QIs. Closest to our work, \citet{zitzler_performance_2003} study a stronger requirement than Pareto compliance that calls for both \emph{compatibility} and \emph{completeness} with respect to the \enquote{better than} relation. For a single indicator $I$, this means that $I(A) > I(B)$ \emph{if and only if} $A$ is better than $B$ under dominance. They show that no indicator can satisfy this requirement. \citet{lizarraga-lizarraga_possibility_2008} question whether the impossibility is relevant for practical applications and show that the proof does not apply when the number of points in each approximation set is bounded.

Even indicators that agree on all comparisons required by Pareto compliance can favor different trade-offs. \citet{obayashi_hypervolume_2007} and \citet{emmerich_reference_2014} make these preferences explicit by assigning different weights to different regions of the objective space when computing Hypervolume. \citet{falcon-cardona_construction_2022} show how to combine a strictly Pareto-compliant indicator with weakly Pareto-compliant indicators to vary preferences while preserving strict compliance.

Finally, \citet{practical_point_of_view} empirically compare selection indicators with different degrees of Pareto compliance to see how Pareto compliance influences algorithms in practice.

\section{Discussion}

We used axioms to study quality indicators for multiobjective optimization. We identified a large class of QIs, which we termed projected-measure indicators, that generalizes many of the most popular indicators. This class of indicators is not only characterized by the three axioms Pareto compliance, continuity, and additivity, but can also be derived from functions evaluating only single points.

Our work shows that employing axioms to analyze QIs is a promising approach that reveals new insights. For instance, \Cref{thm:hypmeasure} provides a concrete guideline for indicator construction: For indicators satisfying the three axioms, the theorem identifies the component measures that a designer can choose. Looking beyond additivity, the theorem establishes where \emph{not} to look. Given the current indicator landscape, the fact that many popular QIs such as Hypervolume, weighted Hypervolume, and $R2$ satisfy our axioms is particularly relevant and unifies an important part of the current QI literature.

At the same time, we view this work to be only the starting point of a broader endeavor to better understand quality indicators via the axiomatic method. In terms of future work, most concretely, because $R2$ satisfies all axioms, \Cref{thm:hypmeasure} shows that $R2$ has a projected measure representation. What are the component measures of (integral) $R2$, and do they admit densities? Answering this question will likely greatly increase understanding of the $R2$ indicator.
Moreover, the concept of additivity poses more questions. The fact that so many widely used indicators satisfy additivity raises the question of how additive indicators differ from non-additive indicators, such as $IGD+$, beyond additivity. Ideally, we would be able to distinguish additive QIs from non-additive QIs by showing that there exist properties that require additivity or that are incompatible with it.

\bibliography{sources}

\clearpage

\appendix

\section{Appendix for \texorpdfstring{\Cref{sec:axioms}}{Section \ref*{sec:axioms}}}

\subsection{Hypervolume and integral \texorpdfstring{$R2$}{R2}}\label{app:hv-r2}
\propqiaxioms*
\begin{proof}
    We will prove the statement separately for the two quality indicators.
    \paragraph{Hypervolume.} For Hypervolume, weak Pareto compliance follows from inclusion of the dominated regions in combination with the monotonicity of volume \citep{zitzler_performance_2003}. Additivity follows easily from the identities $D(A\cup B)=D(A)\cup D(B)$ and $D(A\land B)=D(A)\cap D(B)$, together with the fact that volume satisfies $\Vol(A \cup B) = \Vol(A) + \Vol(B) - \Vol(A \cap B)$.
\begin{multline*}
    HV(A \cup B) = \Vol(D(A \cup B)) = \Vol(D(A) \cup D(B)) = \Vol(D(A)) + \Vol(D(B)) - \Vol(D(A) \cap D(B)) \\
    = \Vol(D(A)) + \Vol(D(B)) - \Vol(D(A \land B)) = HV(A) + HV(B) - HV(A \land B).
\end{multline*}
To prove continuity of Hypervolume, let $A$ be an arbitrary approximation set. For $\varepsilon>0$, define $A^-_\varepsilon$ and $A^+_\varepsilon$ by replacing each coordinate $a_i$ of every $a\in A$ by $\max\{0,a_i-\varepsilon\}$ and $\min\{1,a_i+\varepsilon\}$, respectively. If $d_H(A,B)\leq\varepsilon$, each point in either set is within $\varepsilon$ in every coordinate of a point in the other set. Hence
\[
    D(A^-_\varepsilon)\subseteq D(B)\subseteq D(A^+_\varepsilon).
\]
The volumes of both bounding regions tend to $HV(A)$ as $\varepsilon\to0$: by finite inclusion-exclusion, each is a finite sum of products of box side lengths, which converge to the corresponding side lengths for $A$. The bounds therefore imply continuity of $HV$.

\paragraph{Integral $R2$.}

For integral $R2$, let $C_w(A)=\min_{a\in A}c_w(a)$ and write $R2_{\mathrm{cost}}(A)\coloneqq\int_{\Delta^{d-1}}C_w(A)\,\mathrm{d}w$, so $R2(A)=R2_{\mathrm{cost}}(\{\mathbf{0}\})-R2_{\mathrm{cost}}(A)$. Now let $A, B$ be approximation sets such that $A$ is better than $B$. If $a \in A$ weakly dominates $b \in B$, then $c_w(a)\leq c_w(b)$ for every $w$. Thus, if $A$ is better than $B$, then $C_w(A)\leq C_w(B)$ for every $w$. Using that this inequality is maintained when taking the integral, we derive
\[R2(A) = R2_{\mathrm{cost}}(\{\mathbf{0}\}) - R2_{\mathrm{cost}}(A) \geq R2_{\mathrm{cost}}(\{\mathbf{0}\}) - R2_{\mathrm{cost}}(B) = R2(B), \]
so $R2$ is Pareto compliant.

For additivity, we will use the identities
\[
    C_w(A\cup B)=\min\{C_w(A),C_w(B)\},
    \qquad C_w(A\land B)=\max\{C_w(A),C_w(B)\}.
\]
Together they give
\begin{align*}
    C_w(A\cup B)
    &= \min\{C_w(A),C_w(B)\} \\
    &= C_w(A)+C_w(B)-\max\{C_w(A),C_w(B)\} \\
    &= C_w(A)+C_w(B)-C_w(A\land B),
\end{align*}
which in turn yields additivity of $R2$ due to the linearity of the integral. The identity for $C_w(A \cup B)$ follows directly from the definition of $C_w$.
For the meet, $(a\land b)_i=\min\{a_i,b_i\}$ and each $w_i$ is nonnegative, so
\[
\begin{aligned}
    c_w(a\land b)
    &=\max_{i \in [d]} w_i\bigl(1-\min\{a_i,b_i\}\bigr) \\
    &=\max_{i \in [d]} \max\{w_i(1-a_i),w_i(1-b_i)\} \\
    &=\max\Bigl\{\max_{i \in [d]}w_i(1-a_i),\,
                   \max_{i \in [d]}w_i(1-b_i)\Bigr\} \\
    &=\max\{c_w(a),c_w(b)\}.
\end{aligned}
\]
Taking the minimum over all pairs $a\in A$, $b\in B$ gives
\[
\begin{aligned}
    C_w(A\land B)
    &=\min_{a\in A,\,b\in B}\max\{c_w(a),c_w(b)\}
    \\
    &=\max\{C_w(A),C_w(B)\},
\end{aligned}
\]
since a pair $a,b$ minimizing the two costs separately yields equality in the last expression, and by definition
\[
    \max\{c_w(a), c_w(b)\} \geq \max\{C_w(A), C_w(B)\}.
\]

Finally, for each $w\in\Delta^{d-1}$,
\[
    |c_w(a)-c_w(b)|
    \leq\max_i w_i|a_i-b_i|
    \leq\lVert a-b\rVert_2.
\]
Matching each point to a nearest point of the other set gives $|C_w(A)-C_w(B)|\leq d_H(A,B)$. From there, averaging over $\Delta^{d-1}$ yields $|R2(A)-R2(B)|\leq d_H(A,B)$, proving continuity of the normalized indicator.
\end{proof}

\subsection{Proof of \texorpdfstring{\Cref{thm:hypmeasure}}{Theorem \ref*{thm:hypmeasure}}}\label{app:sec:characterization}

In this part of the Appendix, we provide the proof of \Cref{thm:hypmeasure}, which we restate here.

\thmhypmeasure*

Let us start by collecting the ingredients needed for the proof, namely a small lemma about alternating sums on the hypercube and the Lebesgue--Stieltjes existence criterion for measures.

\begin{lemma}\label{lem:alternating-subsets}
    For any $n \in \mathbb{N}$ with $n \geq 1$, it holds that
    \[
        \sum_{S \subseteq [n]} (-1)^{|S|} = 0.
    \]
\end{lemma}
\begin{proof}
    Consider any $i \in [n]$. Then
    \begin{align*}
        \sum_{S \subseteq [n]} (-1)^{|S|}
        &= \sum_{S \subseteq [n] \setminus \{i\}} (-1)^{|S|}
          + \sum_{S \subseteq [n] \setminus \{i\}} (-1)^{|S \cup \{i\}|} \\
        &= \sum_{S \subseteq [n] \setminus \{i\}}
           \bigl((-1)^{|S|}+(-1)^{|S|+1}\bigr)=0.
    \end{align*}
\end{proof}

The measure existence result we use is stated in \citet[Corollary~3.26]{kallenberg_foundations_2002}.

\begin{corollary}[Lebesgue--Stieltjes measure existence]\label{cor:lebesgue-stieltjes}
    Let $F:\mathbb{R}^m\to\mathbb{R}$ be right-continuous, meaning that $F(x_n)\to F(x)$ whenever $x_n\downarrow x$ coordinatewise. For $u,v\in\mathbb{R}^m$ with $u_i<v_i$ for all $i$, define the rectangle increment
    \[
        \Delta_{u,v}(F)=\sum_{T\subseteq[m]}(-1)^{|T|}F(z^T),
    \]
    where the corner $z^T$ has coordinate $u_i$ if $i\in T$ and $v_i$ otherwise. If $\Delta_{u,v}(F)\geq0$ for every such pair $u,v$, then there exists a Borel measure $\mu$ on $\mathbb{R}^m$ with
    \[
        \mu\left(\prod_{i=1}^m(u_i,v_i]\right)=\Delta_{u,v}(F)
    \]
    for all such $u,v$.
\end{corollary}

\begin{proof}[Proof of \Cref{thm:hypmeasure}]
We start by introducing some notation. Let $u,v\in\mathbb{R}_{\geq0}^d$, with $u_i\leq v_i$ for all $i\in[d]$. For some fixed subset $T\subseteq[d]$ we write $v_T^{\downarrow u}\in\mathbb{R}_{\geq0}^d$ for the vector with
\[
    \left(v_T^{\downarrow u}\right)_j\coloneqq
    \begin{cases}
        u_j & \text{if }j\in T,\\
        v_j & \text{if }j\notin T.
    \end{cases}
\]
For $i\in[d]$, we will also abbreviate $v_{\{i\}}^{\downarrow u}$ by $v_i^{\downarrow u}$ and introduce the explicit shorthand $v_T^\downarrow\coloneqq v_T^{\downarrow\mathbf{0}}$ (resp. $v_i^\downarrow\coloneqq v_i^{\downarrow\mathbf{0}}$) whenever we set $u$ to $\mathbf{0}$. For a subset $S\subseteq[d]$, we write $\bar S\coloneqq[d]\setminus S$.

Suppose first that $I$ satisfies weak Pareto compliance, continuity, and additivity. For each nonempty $S\subseteq[d]$, define
\[
    h_S^I(v)=I(\{v^\downarrow_{\bar S}\})
        -I(\{v^\downarrow_{\{i\}\cup\bar S}\mid i\in S\}).
\]
The first term scores the point obtained from $v$ by setting all coordinates outside $S$ to zero. The second term scores the set of points obtained by also setting coordinate $i$ to zero, for each $i\in S$. Every point in the second set differs from $v$ in at most one coordinate in $S$. Therefore, the subtraction isolates the contribution from using all coordinates in $S$ together.
We set $h_\emptyset^I(v)\coloneqq I(\{\mathbf{0}\})=0$. We start by proving that for any single point $v\in\mathbb{R}_{\geq0}^d$, it holds that
\[
    I(\{v\})=\sum_{\emptyset\neq S\subseteq[d]}h_S^I(v).
\]
For $S\neq\emptyset$, using \Cref{lem:additive} in the second equality, we obtain
\begin{align}
    h_S^I(v)
    &=I(\{v^\downarrow_{\bar S}\})
        -I(\{v^\downarrow_{\{i\}\cup\bar S}\mid i\in S\})\notag\\
    &=I(\{v^\downarrow_{\bar S}\})
        -\sum_{\emptyset\neq T\subseteq S}(-1)^{|T|+1}
        I\left(\left\{\bigwedge_{i\in T}v^\downarrow_{\{i\}\cup\bar S}\right\}\right)\notag\\
    &=I(\{v^\downarrow_{\bar S}\})
        +\sum_{\emptyset\neq T\subseteq S}(-1)^{|T|}
        I(\{v^\downarrow_{T\cup\bar S}\})\notag\\
    &=\sum_{T\subseteq S}(-1)^{|T|}I(\{v^\downarrow_{T\cup\bar S}\})\notag\\
    &=\sum_{\bar S\subseteq T\subseteq[d]}(-1)^{|T|-|\bar S|}
        I(\{v^\downarrow_T\}).\label{eq:h-s-alternating}
\end{align}
The final sum in \eqref{eq:h-s-alternating} also gives $h_\emptyset^I(v)$ when $S=\emptyset$, since $I(\{\mathbf{0}\})=0$. Summing over $S$ gives
\begin{align*}
    \sum_{S\subseteq[d]}h_S^I(v)
    &=\sum_{S\subseteq[d]}\sum_{\bar S\subseteq T\subseteq[d]}
        (-1)^{|T|-|\bar S|}I(\{v^\downarrow_T\})\\
    &=\sum_{T\subseteq[d]}I(\{v^\downarrow_T\})
        \sum_{R\subseteq T}(-1)^{|T|-|R|}\\
    &=I(\{v\}).
\end{align*}
In the last equality, all inner sums vanish except the one for $T=\emptyset$, by \Cref{lem:alternating-subsets}. For the last remaining term we use that $v^\downarrow_\emptyset=v$.

Fix a nonempty $S\subseteq[d]$. To construct $\mu_S$ using \Cref{cor:lebesgue-stieltjes}, we must show that the extension of $h_S^I$ by zero to $\mathbb{R}^S$ is right-continuous and has nonnegative rectangle increments.

Since $h_S^I$ depends only on the coordinates in $S$, we first regard it as a function on $\mathbb{R}_{\geq0}^S$. Next, $h_S^I$ is continuous because in the alternating sum in \eqref{eq:h-s-alternating} each term $I(\{v^\downarrow_T\})$ is continuous, since $I$ satisfies continuity.

On $\mathbb{R}_{\geq0}^S$, it remains to show that the rectangle increments are nonnegative. For each $h_S^I$ and $u,v\in\mathbb{R}_{\geq0}^d$ with $u\leq v$ and $u_j=v_j=0$ for $j\notin S$, the \emph{rectangle increment} is given by
\[
    \Delta_{u,v}(h_S^I)=\sum_{T\subseteq S}(-1)^{|T|}h_S^I(v_T^{\downarrow u}).
\]
To show nonnegativity, define $g_T(v)\coloneqq I(\{v^\downarrow_{\bar T}\})$ for $T\subseteq[d]$. Equation~\eqref{eq:h-s-alternating} gives $h_S^I=\sum_{T\subseteq S}(-1)^{|S|-|T|}g_T$. First note that the rectangle increment is linear by definition, so
\[
    \Delta_{u,v}(h_S^I)=\sum_{T\subseteq S}(-1)^{|S|-|T|}\Delta_{u,v}(g_T).
\]
We now claim that $\Delta_{u,v}(g_T)=0$ for all $T\subsetneq S$. Consider that
\[
    \Delta_{u,v}(g_T)=\sum_{U\subseteq S}(-1)^{|U|}g_T(v_U^{\downarrow u}).
\]
Now let $i\in S\setminus T$. For any $U\subseteq S\setminus\{i\}$, it holds that
\[
    g_T(v_{U\cup\{i\}}^{\downarrow u})=g_T(v_U^{\downarrow u}).
\]
The two vectors agree on the coordinates in $T$, and $g_T$ sets all coordinates outside $T$ to zero before applying $I$. These two terms have opposite signs and cancel out in the sum above. Thus, $\Delta_{u,v}(g_T)=0$ for all $T\subsetneq S$.
We derive that
\begin{equation*}
    \Delta_{u,v}(h_S^I) =\Delta_{u,v}(g_S) =\sum_{T\subseteq S}(-1)^{|T|}I(\{v_T^{\downarrow u}\}) =I(\{v\})-I(V),
\end{equation*}
where $V\coloneqq\{v_i^{\downarrow u}\mid i\in S\}$. Note that the last equality follows from \Cref{lem:additive}, since the meet of the points of $V$ indexed by a nonempty $T\subseteq S$ is $v_T^{\downarrow u}$. If $u_i<v_i$ for every $i\in S$, then $\{v\}$ is better than $V$, so weak Pareto compliance gives $I(\{v\})-I(V)\geq0$. If $u_i=v_i$ for some $i\in S$, the rectangle increment is zero by cancellation. Thus, all rectangle increments of $h_S^I$ are nonnegative.

Because \Cref{cor:lebesgue-stieltjes} requires functions that are defined on all of $\mathbb{R}^S$, we extend $h_S^I$ by zero wherever any coordinate is negative. If coordinate $i\in S$ is zero, the terms in \eqref{eq:h-s-alternating} indexed by $T$ and $T\cup\{i\}$ cancel for each $T$ with $\bar S\subseteq T\subseteq[d]\setminus\{i\}$. Thus $h_S^I$ vanishes whenever a coordinate is $0$, and the extension remains continuous. In particular, for $v\in\mathbb{R}_{\geq0}^S$, we have $h_S^I(v)=\Delta_{\mathbf{0},v}(h_S^I)\geq0$. If a box has a nonpositive upper endpoint in some coordinate, all its corner values vanish, and the increment is $0$. Otherwise, replacing negative lower endpoints by zero leaves the increment unchanged. The extension thus has nonnegative increments on $\mathbb{R}^S$.

We have now established all the requirements to apply \Cref{cor:lebesgue-stieltjes} to this extension. It gives a Borel measure $\nu_S$ on $\R^S$ such that the mass of each half-open box equals the rectangle increment of the extension over that box. On $\mathbb{R}_{\geq0}^S$, define $\mu_S(E)=\nu_S(E\cap(0,\infty)^S)$ for each Borel set $E$. For $v$ with all $v_i>0$, the increment on $\prod_{i\in S}(0,v_i]$ equals $h_S^I(v)$ because every other corner has a zero coordinate. If any $v_i=0$, both the anchored box mass and $h_S^I(v)$ vanish. Thus,
\[
    \mu_S\left(\prod_{i\in S}[0,v_i]\right)=h_S^I(v).
\]
Every bounded box is contained in a box of this form and therefore has finite measure. It remains to show that $\mu_S$ assigns zero mass to every axis-aligned hyperplane, that is,
\[
    \mu_S\bigl(\{x\in\mathbb{R}_{\geq0}^S:x_i=t\}\bigr)=0
    \qquad\text{for every }i\in S\text{ and }t\geq0.
\]
For $t=0$, this holds by construction. For $t>0$, relabel the coordinates in $S$ so that $i=1$. Fix $M>0$ and define
\[
    B=[0,t]\times[0,M]^{|S|-1},
    \qquad
    B_\varepsilon=[0,t-\varepsilon]\times[0,M]^{|S|-1}
    \quad (0<\varepsilon<t).
\]
As $\varepsilon$ decreases to zero, the boxes $B_\varepsilon$ increase to $[0,t)\times[0,M]^{|S|-1}$, so
\[
    \mu_S\bigl(\{t\}\times[0,M]^{|S|-1}\bigr)
    =\mu_S(B)-\lim_{\varepsilon\downarrow0}\mu_S(B_\varepsilon)=0,
\]
where the last equality follows from continuity of $h_S^I$ at $(t,M,\ldots,M)$, since $\mu_S(B_\varepsilon)=h_S^I(t-\varepsilon,M,\ldots,M)$. If we now let $M$ tend to infinity, the entire hyperplane must have mass $0$.

We have now shown that $I(\{v\})=\sum_{\emptyset\neq S\subseteq[d]}\mu_S(D_S(\{v\}))$, with the $\mu_S$ fulfilling the properties described in \Cref{thm:hypmeasure}. For any approximation set $A$ and nonempty $J\subseteq A$, the projected box of $\bigwedge_{a\in J}a$ is the intersection of the projected boxes of the points in $J$. Applying \Cref{lem:additive} to $I$ and the inclusion-exclusion formula to each measure gives
\[
    I(A)=\sum_{\emptyset\neq S\subseteq[d]}\mu_S(D_S(A)).
\]

To see that the representation is unique, suppose that measures $\widetilde\mu_S$ also give such a representation. In the evaluation of $g_T(v)$, all coordinates outside $T$ are set to zero. Since the measures assign zero mass to the hyperplanes where some coordinate is $0$, only subsets of $T$ contribute, giving
\[
    \sum_{\emptyset\neq U\subseteq T}
        \mu_U\left(\prod_{i\in U}[0,v_i]\right)
    =g_T(v)
    =\sum_{\emptyset\neq U\subseteq T}
        \widetilde\mu_U\left(\prod_{i\in U}[0,v_i]\right).
\]
When $T=\{i\}$, each side contains only one term, so $\mu_{\{i\}}$ and $\widetilde\mu_{\{i\}}$ agree on $[0,v_i]$ for every $v_i\geq0$. For larger $T$, we can then subtract all lower-dimensional terms to obtain agreement on every box $\prod_{i\in T}[0,v_i]$. These boxes generate the Borel $\sigma$-algebra on $\mathbb{R}_{\geq0}^T$. Thus $\mu_T=\widetilde\mu_T$ for every nonempty $T$. This concludes the proof of the backward direction.

To prove the forward direction, let $I$ be a projected-measure indicator, so that $I(A)=\sum_{\emptyset\neq S\subseteq[d]}\mu_S(D_S(A))$. If $A$ is better than $B$, then $D_S(B)\subseteq D_S(A)$ for every nonempty $S\subseteq[d]$, so $I$ is weakly Pareto compliant. Moreover,
\[
\begin{aligned}
    &D_S(A\cup B)=D_S(A)\cup D_S(B),
    \\ &D_S(A\land B)=D_S(A)\cap D_S(B),
\end{aligned}
\]
so additivity follows from the inclusion-exclusion identity for measures.

To prove continuity, suppose that $A_n\to A$ in Hausdorff distance. We bound $D_S(A_n)$ by moving each point of $A$ slightly down or up in every coordinate. For this, set $\varepsilon_n=\sup_{k\geq n}d_H(A_k,A)$, so that $\varepsilon_n$ decreases to zero. For each $a\in A$ and $i\in[d]$, define
\[
    (a_n^-)_i=\max\{0,a_i-\varepsilon_n\},
    \qquad
    (a_n^+)_i=a_i+\varepsilon_n.
\]
Write $A_n^-=\{a_n^-\mid a\in A\}$ and $A_n^+=\{a_n^+\mid a\in A\}$. Each point of $A$ is within $\varepsilon_n$ of a point of $A_n$, and conversely. Hence
\[
    D_S(A_n^-)\subseteq D_S(A_n)\subseteq D_S(A_n^+).
\]
If $x\in\mathbb{R}_{\geq0}^S$ lies outside $D_S(A)$, then for each $a\in A$ we have $x_i>a_i$ for some $i\in S$. Since $A$ is finite and $\varepsilon_n\downarrow0$, $x$ eventually lies outside every enlarged box. Thus $\bigcap_n D_S(A_n^+)=D_S(A)$.

If some $a\in A$ satisfies $x_i<a_i$ for every $i\in S$, then $x\in D_S(A_n^-)$ for all sufficiently large $n$. Hence $\bigcup_n D_S(A_n^-)$ covers $D_S(A)$ except possibly on the finitely many hyperplanes $x_i=a_i$, each of which has $\mu_S$-measure zero.

The regions $D_S(A_n^-)$ increase with $n$, while the regions $D_S(A_n^+)$ decrease and $\mu_S(D_S(A_1^+))$ is finite. Taking the measures of their union and intersection gives
\[
\begin{aligned}
    \lim_{n\to\infty}\mu_S(D_S(A_n^-))
    &=\mu_S\left(\bigcup_n D_S(A_n^-)\right)=\mu_S(D_S(A)),\\
    \lim_{n\to\infty}\mu_S(D_S(A_n^+))
    &=\mu_S\left(\bigcap_n D_S(A_n^+)\right)=\mu_S(D_S(A)).
\end{aligned}
\]
By monotonicity of $\mu_S$, the set inclusions above give, for every $n$,
\[
    \mu_S(D_S(A_n^-))\leq\mu_S(D_S(A_n))\leq\mu_S(D_S(A_n^+)).
\]
Since both bounds converge to $\mu_S(D_S(A))$, so does $\mu_S(D_S(A_n))$. Summing over all nonempty $S\subseteq[d]$ gives $I(A_n)\to I(A)$, as desired. Finally, $I$ is finite and nonnegative, and $I(\{\mathbf{0}\})=0$ because each $\mu_S$ assigns zero mass to the origin.
\end{proof}

\corstrict*

\begin{proof}[Proof of \Cref{cor:strict}]
Let $I\in\mathcal{I}_{\mathrm{pm}}$ be represented by measures satisfying the stated positivity condition. By \Cref{thm:hypmeasure}, $I$ satisfies continuity and additivity. To show strict Pareto compliance, let $A, B$ be approximation sets and $A$ be better than $B$. Then $D_S(B)\subseteq D_S(A)$ for every nonempty $S\subseteq[d]$, so none of the projected measures decreases. It remains to show that at least one of the $\mu_S$ increases strictly.

Choose $a\in A$ that is not weakly dominated by any $b\in B$, and let $T=\{i\in[d]:a_i>0\}$. This set is nonempty because every point of $B$ weakly dominates $\mathbf{0}$. For each $i\in T$, set
\[
    u_i=\max\bigl(\{0\}\cup\{b_i:b\in B,\ b_i<a_i\}\bigr).
\]
Because $B$ is finite, $0\leq u_i<a_i$ for every $i\in T$. The box
\[
    Q=\prod_{i\in T}(u_i,a_i]
\]
is contained in $D_T(A)$ and has positive side lengths. It is disjoint from $D_T(B)$: Because $a$ is not weakly dominated by any $b \in B$, for every $b\in B$, there is an $i\in T$ with $b_i<a_i$, and hence $b_i\leq u_i$. No point of $Q$ is weakly dominated by the projection of a point in $B$ onto $T$. The positivity condition now gives
\[
    I(A)-I(B)
    \geq\mu_T(D_T(A))-\mu_T(D_T(B))
    \geq\mu_T(Q)>0.
\]
Thus, $I$ is strictly Pareto compliant.

On the other hand, let $I$ satisfy strict Pareto compliance, continuity, and additivity. Since strict Pareto compliance implies weak Pareto compliance, \Cref{thm:hypmeasure} gives a representation
\[
    I(A)=\sum_{\emptyset\neq S\subseteq[d]}\mu_S(D_S(A))
\]
with $I\in\mathcal{I}_{\mathrm{pm}}$. Now suppose that one of the measures fails the positivity condition. Then there exist a nonempty $T\subseteq[d]$ and $u,v\in\mathbb{R}_{\geq0}^T$ with $u<v$ such that
\[
    \mu_T\left(\prod_{i\in T}(u_i,v_i]\right)=0.
\]
Extend $u$ and $v$ to vectors in $\mathbb{R}_{\geq0}^d$ by setting their coordinates outside $T$ to zero, without changing notation. Consider the sets
\[
    U=\{v\},\qquad V=\{v_i^{\downarrow u}:i\in T\},
\]
where $v_i^{\downarrow u}$ is obtained from $v$ by replacing its $i$-th coordinate by $u_i$. By definition, $U$ is better than $V$: $v$ weakly dominates every point of $V$, and no point of $V$ weakly dominates $v$.

However, all component measures give the same values to the projected dominated regions of $U$ and $V$. For $S=T$, we have
\[
    D_T(U)\setminus D_T(V)=\prod_{i\in T}(u_i,v_i],
\]
so $\mu_T(D_T(U))=\mu_T(D_T(V))$ by assumption. For $S\not\subseteq T$, there is an $i\in S\setminus T$, whose coordinate is zero in every point of $U$ and $V$. Hence, both projected dominated regions have $\mu_S$-measure zero, because $\mu_S$ assigns no mass to the coordinate faces at zero. Finally, if $\emptyset\neq S\subsetneq T$, choose $i\in T\setminus S$. The point $v_i^{\downarrow u}\in V$ has the same projection onto $S$ as $v$, so $D_S(U)=D_S(V)$.

Consequently, $I(U)=I(V)$, contradicting strict Pareto compliance. Every $\mu_S$ must therefore satisfy the stated positivity condition.
\end{proof}

\subsection{Independence of the axioms}\label{app:independence}

For $d\geq2$, all three axioms are needed to characterize the class $\mathcal{I}_{\mathrm{pm}}$: For any pair of these axioms, there is an indicator satisfying those two axioms but not the third one.
\begin{example}[Independence of the axioms]\label{ex:axiom-independence}
    \normalfont
    Let $d\geq2$, let $A\subseteq\mathbb{R}_{\geq0}^d$ be a nonempty finite approximation set, and let $e_i$ denote the $i$-th standard basis vector. Consider the following indicators.
    \begin{enumerate}
        \item Using $\mathds{1}$ to denote the indicator function, define
        \[
            I_c(A)=\mathds{1}_{\{\mathbf{1}\in D(A)\}}
            =\begin{cases}
                1 & \text{if }\mathbf{1}\in D(A),\\
                0 & \text{otherwise}.
            \end{cases}
        \]
        This indicator satisfies weak Pareto compliance and additivity, but not continuity, because it has a jump point at $\mathbf{1}$. The scores of $\{(1-1/n)\mathbf{1}\}$ are zero for every $n\geq1$, but the limit $\{\mathbf{1}\}$ has score one.

        \item Let $g:\mathbb{R}_{\geq0}\to\mathbb{R}_{\geq0}$ be any continuous function with $g(0)=0$ that is not nondecreasing. Writing $m(A)\coloneqq\max_{a\in A}a_1$, the indicator
        \[
            I_P(A)=g(m(A))
        \]
        satisfies continuity and additivity, but not weak Pareto compliance.
        Continuity follows immediately from the continuity of $m$ and $g$. Additivity holds because $m(A\cup B)=\max\{m(A),m(B)\}$ and $m(A\land B)=\min\{m(A),m(B)\}$, so $I_P(A\cup B)$ and $I_P(A\land B)$ are $I_P(A)$ and $I_P(B)$ in some order. However, there exist $0\leq s<t$ with $g(s)>g(t)$, so $\{te_1\}$ is better than $\{se_1\}$ but receives a smaller score.

        \item The indicator $I_a(A)=HV(A)^2$ satisfies continuity and weak Pareto compliance, but not additivity. However, squaring preserves all rankings induced by Hypervolume, so this example only changes the numerical scale. A more substantial example is $IGD^+$ \citep{gaspar-cunha_modified_2015} with reference set $\{\mathbf{1}\}$, after normalization to our convention: it also satisfies continuity and weak Pareto compliance, but cannot even be obtained by a strictly increasing transformation of a projected-measure indicator. The normalization and proofs are given in \Cref{sec:nonadditive-examples}.
    \end{enumerate}
    All four indicators are nonnegative and assign $0$ to $\{\mathbf{0}\}$.
\end{example}

\label{sec:nonadditive-examples}
We give the details for the nonadditive indicators in \Cref{ex:axiom-independence}, with $d\geq2$.

\paragraph{Squared hypervolume.}
Continuity and weak Pareto compliance of $I_a(A)=HV(A)^2$ follow from those of Hypervolume, since squaring is continuous and strictly increasing on $\mathbb{R}_{\geq0}$. Note that this also shows that $I_a$ and Hypervolume induce the same rankings, so additivity imposes specific numerical constraints in addition to constraining the produced rankings. To see that $HV^2$ is not additive, take $A=\{(1/2, 1)\}$ and $B=\{(1, 1/2)\}$. Their hypervolumes are $1/2$, while $HV(A\cup B)=3/4$ and $HV(A\land B)=1/4$, so
\[
    I_a(A)+I_a(B)=\frac12\neq\frac58=I_a(A\cup B)+I_a(A\land B).
\]

\paragraph{Normalized $IGD^+$.}
For maximization and the reference set $\{\mathbf{1}\}$, the common smaller-is-better form of $IGD^+$ \citep{gaspar-cunha_modified_2015} is
\[
    G(A)=\min_{a\in A}\sqrt{\sum_{i=1}^d\max\{1-a_i,0\}^2}.
\]
We normalize it by setting $IGD^+(A)=\sqrt{d}-G(A)$. Since $0\leq G(A)\leq\sqrt{d}$ for approximation sets in $\mathbb{R}^d_{\geq0}$ and $G(\{\mathbf{0}\})=\sqrt{d}$, the normalized indicator is nonnegative and vanishes at $\{\mathbf{0}\}$. Increasing any coordinate cannot increase the distance in the definition of $G$, which proves weak Pareto compliance of $IGD^+$.

To prove continuity, suppose that $A_n\to A$ in Hausdorff distance. For this proof, suppose that $A, A_n \subseteq [0, 1]^d$. The general proof is similar.

Fix $\varepsilon>0$. Because $A_n$ converges to $A$, we can let $N$ be large enough that $d_H(A_N,A)<\varepsilon$. Choose $a^*\in A$ nearest to $\mathbf{1}$, so that $\|\mathbf{1}-a^*\|_2=G(A)$. By the definition of Hausdorff distance, some $a\in A_n$ satisfies $\|a-a^*\|_2<\varepsilon$. The triangle inequality then gives
\[
    G(A_n)\leq\|\mathbf{1}-a\|_2
    \leq\|\mathbf{1}-a^*\|_2+\|a^*-a\|_2
    <G(A)+\varepsilon.
\]
Interchanging $A$ and $A_n$ gives $G(A)<G(A_n)+\varepsilon$. Thus $|G(A_n)-G(A)|<\varepsilon$ for all sufficiently large $n$, which proves continuity of $G$ and hence of $IGD^+$.

To show that $IGD^+$ does not satisfy additivity, take $A=\{(0,1)\}$ and $B=\{(1,0)\}$ in two dimensions. Then
\[
    G(A)=G(B)=G(A\cup B)=1,
    \qquad G(A\land B)=\sqrt{2}.
\]
Thus, three of the normalized scores are equal and the fourth is strictly smaller, which contradicts additivity because $G(A) = G(B) = G(A \cup B) = x \in \R_{\geq 0}$ must imply $G(A \land B) = x$.
This shows that even applying any monotonic function, as we have done for $HV^2$ to destroy additivity, cannot restore additivity in this case.

\section{Appendix for \texorpdfstring{\Cref{sec:single}}{Section \ref*{sec:single}}}\label{app:sec:single}

\lemadditive*
\begin{proof}[Proof of \Cref{lem:additive}]
    The proof here follows a classic proof of the inclusion-exclusion formula. We prove the statement by induction on the number $n$ of listed points, allowing repetitions. For $n = 1$ the formula reduces to $I(A) = I(\{x^{(1)}\})$, so the statement is true.
    Now suppose the statement holds for all $1 \leq k \leq n$, and let $A = \{x^{(1)}, \dots, x^{(n+1)}\}$ and $A_n = \{x^{(1)}, \dots, x^{(n)}\}$. Writing $y=x^{(n+1)}$, we can calculate that
    \begin{align*}
        I(A) &= I(A_n)+I(\{y\})-I(A_n\land\{y\}) \\
             &= \sum_{\emptyset\neq S\subseteq[n]}(-1)^{|S|+1}
                I\left(\left\{\bigwedge_{j\in S}x^{(j)}\right\}\right)
                +I(\{y\}) \\
             &\,-\sum_{\emptyset\neq S\subseteq[n]}(-1)^{|S|+1}
                I\left(\left\{\bigwedge_{j\in S}x^{(j)}\land y\right\}\right) \\
             &= \sum_{\emptyset\neq S\subseteq[n]}(-1)^{|S|+1}
                I\left(\left\{\bigwedge_{j\in S}x^{(j)}\right\}\right)
             \\ &\,+\sum_{S\subseteq[n]}(-1)^{|S|}
                I\left(\left\{\bigwedge_{j\in S\cup\{n+1\}}x^{(j)}\right\}\right) \\
             &= \sum_{\emptyset\neq S\subseteq[n+1]}(-1)^{|S|+1}
                I\left(\left\{\bigwedge_{j\in S}x^{(j)}\right\}\right).
    \end{align*}
    Here, we apply the induction hypothesis to the two lists of $n$ points defining
    \[
        A' = \{x^{(1)}, \dots, x^{(n)}\},
    \]
    \[
        A'' = \{x^{(j)} \land x^{(n+1)} \mid j\in[n]\}.
    \]
\end{proof}

\propeasysingle*

\begin{proof}[Proof of \Cref{prop:easysingle}]
    Let $A$ be an approximation set. We first show that if $b \in \R^d_{\geq 0}$ and $b$ is weakly dominated by some $a \in A$, then $I_g(A \cup \{b\}) = I_g(A)$. Writing $\bigwedge T$ for the meet of the points in a nonempty set $T$, we obtain
    \begin{align*}
        I_g(A \cup \{b\})
        &= I_g(A)
        + \sum_{S\subseteq A\setminus\{a\}}(-1)^{|S|}
            g\left(\bigwedge(S\cup\{b\})\right)\\
        &\quad + \sum_{S\subseteq A\setminus\{a\}}(-1)^{|S|+1}
            g\left(\bigwedge(S\cup\{a,b\})\right)\\
        &= I_g(A).
    \end{align*}
    Here, the last two sums cancel out because $a \land b = b$, since $a$ weakly dominates $b$.
    As a consequence, repeated application of this observation reveals that for any $B$ such that every $b \in B$ is dominated by some $a \in A$, it holds that $I_g(A \cup B) = I_g(A)$.

    Now, let $A, B$ again be arbitrary approximation sets. Set $C=A\land B$. Each point $a\land b$ of $C$ is weakly dominated by both $a$ and $b$, so we may append $C$ to either set without affecting $I_g$. This gives that
    \begin{align*}
        I_g(A\cup B)
        &= I_g(A\cup B\cup C)\\
        &= I_g(A\cup C)+I_g(B\cup C)-I_g(C)\\
        &= I_g(A)+I_g(B)-I_g(A\land B).
    \end{align*}
    For the second equality, we group all terms from formula \eqref{eq:single-extension}. If we group terms for subsets $S \subseteq A \cup C$, we get the first term. Similarly, if we group terms for subsets $S \subseteq B \cup C$, we get the second term, but because these two overlap in the subsets $S \subseteq C$, we need to subtract $I_g(C)$ to avoid double counting. We then claim that all other terms cancel out. For each remaining term, let $X$ be the subset indexing that term. Then this $X$ must contain some $a \in A \setminus C$ and $b \in B \setminus C$. The two terms corresponding to index sets $X' \setminus \{a \land b\}$ and $X'' \cup \{a \land b\}$ cancel out, since their cardinality varies by $1$ so they have different signs, and $I_g(\bigwedge X') = I_g(\bigwedge X'')$ since adding $a \land b$ leaves the meet unchanged, given that $a$ and $b$ are already involved in the meet. Uniqueness follows from \Cref{lem:additive}, whose proof also applies to real-valued set functions.

    Now suppose $g$ is continuous and $A^k\to A$ in Hausdorff distance, with $|A^k|,|A|\leq N$. Write $A=\{a^{(1)},\dots,a^{(m)}\}$ and let $\varepsilon_k=d_H(A^k,A)$. For each $a^{(i)}$, define
    \[
        A_k^i=\{x\in A^k\mid \|x-a^{(i)}\|_2\leq\varepsilon_k\}.
    \]
    By the definition of Hausdorff distance, each $A_k^i$ is nonempty and
    \[
        A^k=\bigcup_{i=1}^m A_k^i.
    \]
    List the points of each $A_k^i$, repeating its first point until the list has length $N$. Concatenating these lists gives a list $x_k^{(1)},\dots,x_k^{(mN)}$ for $A^k$. List $A$ in the same order, repeating each $a^{(i)}$ exactly $N$ times, and denote its entries by $x^{(1)},\dots,x^{(mN)}$. Then $\|x_k^{(j)}-x^{(j)}\|_2\leq\varepsilon_k\to0$ for every $j$. Since $g$ and the coordinatewise meet are continuous, \eqref{eq:single-extension} gives
    \[
        I_g(A^k)
        =\sum_{\emptyset\neq J\subseteq[mN]}(-1)^{|J|+1}
          g\left(\bigwedge_{j\in J}x_k^{(j)}\right)
        \longrightarrow
        \sum_{\emptyset\neq J\subseteq[mN]}(-1)^{|J|+1}
          g\left(\bigwedge_{j\in J}x^{(j)}\right)
        =I_g(A).
    \]
\end{proof}

To highlight why the parameter $N$ is necessary, we give a counterexample here, showing that the additive extension may not satisfy Hausdorff continuity if the set sizes can be unbounded.
\begin{example}[Continuous singleton scores may not give a continuous extension]\label{app:ex:single-continuity}
    \normalfont
    In two dimensions, let $g(x)=\sqrt{(x_1+x_2-2)_+}$. This function is continuous, nonnegative, coordinatewise nondecreasing, and satisfies $g(\mathbf{0})=0$. Nevertheless, consider
    \[
        A_n=\left\{\left(1+\frac{k}{n^2},\,1+\frac{1-k}{n^2}\right):k=0,\dots,n-1\right\}.
    \]
    These sets converge to $\{(1,1)\}$ in Hausdorff distance. Each point has score $1/n$, whereas the meet of any two or more distinct points has coordinate sum at most $2$ and hence score zero. Thus,
    \[
        I_g(A_n)=1\quad\text{for every }n,
        \qquad I_g(\{(1,1)\})=0.
    \]
    Therefore continuity of $g$ alone does not ensure Hausdorff continuity of its additive extension.
\end{example}

\thmpointchar*
\begin{proof}[Proof of \Cref{thm:pointchar}]
    Suppose first that $I_g$ is weakly Pareto compliant and $x , b^{(1)}, \dots, b^{(m)} \in \R^d_{\geq 0}$. For
    \[
        V=\{x\land b^{(j)}:j\in[m]\},
    \]
    we have that $x$ weakly dominates every point of $V$, so $D(V)\subseteq D(x)$. By \Cref{prop:easysingle} and weak Pareto compliance, $g(x)-I_g(V)\geq0$. Expanding $I_g(V)$ by \eqref{eq:single-extension} gives precisely \eqref{eq:single-alternating}, proving the second condition.

    Conversely, assume the second condition holds. For $B=\{b^{(1)},\dots,b^{(m)}\}$, additivity and \eqref{eq:single-extension} give
    \[
        I_g(B\cup\{x\})-I_g(B)
        =g(x)-I_g(\{x\}\land B)
        =\sum_{J\subseteq[m]}(-1)^{|J|}
          g\left(x\land\bigwedge_{j\in J}b^{(j)}\right)\geq0,
    \]
    where the inequality is \eqref{eq:single-alternating}. Thus adding a point never decreases the score. Adding the points of $A$ to $B$ one at a time gives $I_g(A\cup B)\geq I_g(B)$. If $A$ is better than $B$, then $D(A\cup B)=D(A)$, and because $I_g$ only depends on $D(A)$ (as established in \Cref{prop:easysingle}), $I_g(A)=I_g(A\cup B)\geq I_g(B)$.

In addition to the conditions we just proved, suppose also that $g$ is continuous. For an arbitrary sequence $A_k\to A$, put $\varepsilon_k=d_H(A_k,A)$ and define
    \[
\begin{aligned}
        &A_k^-\coloneqq\{((a_i-\varepsilon_k)_+)_{i=1}^d:a\in A\},
        \\
        &A_k^+\coloneqq\{(a_i+\varepsilon_k)_{i=1}^d:a\in A\},
    \end{aligned}
\]
    where $t_+=\max\{t,0\}$. Then
    \[
\begin{aligned}
        &D(A_k^-)\subseteq D(A_k)\subseteq D(A_k^+),
        \\
        &I_g(A_k^-)\leq I_g(A_k)\leq I_g(A_k^+).
    \end{aligned}
\]
    Both $A_k^-$ and $A_k^+$ converge to $A$ and have cardinality at most $|A|$, so their scores converge to $I_g(A)$ by \Cref{prop:easysingle} and so must $I_g(A_k)$. Conversely, continuity of $I_g$ implies continuity of $g$ by restriction to singleton sets. 
\end{proof}

\end{document}